\documentclass[cameraready]{ieeeconf}
\usepackage{booktabs}
\ifdefined\pdfminorversion\pdfminorversion=7\fi
\title{Free-RUA: Training-Free Robotic Manipulation via Action-Conditioned 3D Grounding}

\addauthor{Yansong Lin}{1}
\addauthor{Zheng Zhou}{1}
\addauthor{Jielei Wang}{1}
\protected\def\correspondingmark{\textsuperscript{*}}
\addauthor{Guoming Lu\correspondingmark}{1}
\addaffiliation{1}{}{\normalsize
\mbox{Laboratory of Intelligent Collaborative Computing, University of Electronic Science and Technology of China, China}\\
\texttt{yansonglin@std.uestc.edu.cn}\qquad\texttt{lugm@uestc.edu.cn}}
\firstcolumnfootnote{\textsuperscript{*}Corresponding author: Guoming Lu (\texttt{lugm@uestc.edu.cn}).}

\newcommand{\pt}[1]{\mathbf{#1}}
\begin{document}
\maketitle
\begin{abstract}
Vision-language models (VLMs) excel at 2D visual grounding, yet locating an object in an image does not tell a robot where to position its gripper in 3D. Existing approaches often incur substantial post-training costs or inference latency from repeated visual queries. We propose Free-RUA, a training-free robot-use agent for action-conditioned 3D grounding. A frozen VLM predicts the action, target, and geometry class. Based on these predictions, a controller decides whether to inspect the target, refine an image point, or use the available depth. The controller offsets measured surface points to compute 3D waypoints and adjusts them using execution feedback. On LIBERO, Free-RUA with Qwen3.8-27B achieves a success rate comparable to that of a strong post-trained agent while reducing mean episode time by 31.7\%. On LIBERO-PRO Object, Free-RUA achieves at least 80\% success with both Qwen and InternVL without further adaptation.
\end{abstract}

\section{Introduction}
\suppressfloats[t]
\begin{figure}[t]
\centering
\includegraphics[width=\columnwidth]{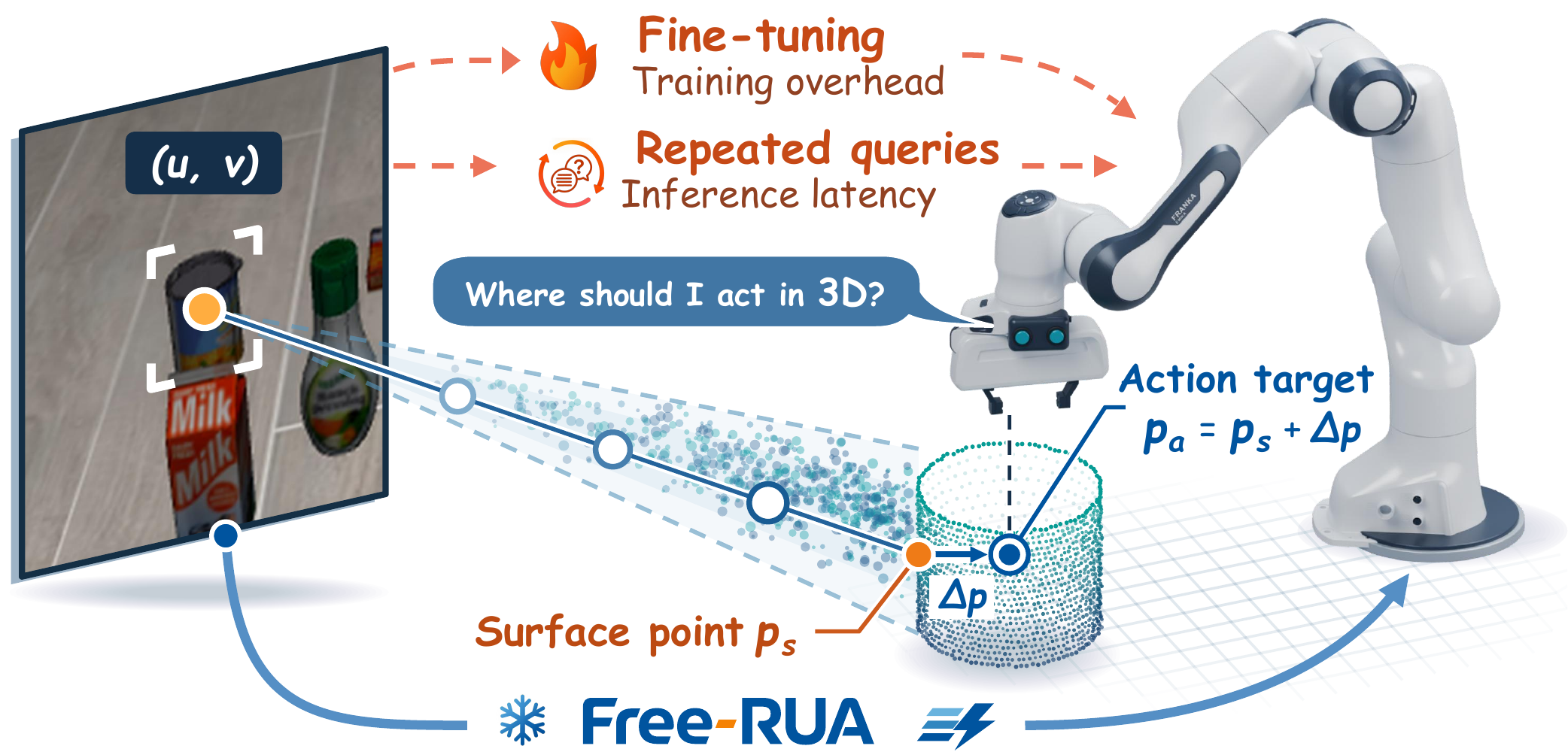}
\caption{\textbf{Why is 2D localization insufficient?} Depth at pixel $(u,v)$ in the LIBERO image gives a surface point $\pt p_s$ (orange). For the gripper to close around the object, its center must move inward to $\pt p_a$ (blue). Free-RUA computes this offset $\Delta\pt p$ from geometry without another VLM query. The ray, point cloud and robot are schematic.}
\label{fig:intro}
\end{figure}

Recent advances in vision-language models (VLMs) have demonstrated remarkable capabilities in visual understanding and spatial reasoning. In particular, visual grounding enables VLMs to associate language with image regions~\cite{yang2023som}, identify manipulation-relevant keypoints~\cite{fang2024moka}, and refine spatial predictions~\cite{nasiriany2024pivot}. These advances open new opportunities for extending pretrained VLMs to embodied interaction.

Despite these advances, a fundamental gap remains between semantic understanding and physical interaction. While visual grounding identifies where an object appears in an image, robotic manipulation requires determining where and how to interact with it in 3D space. Even accurate 2D localization and depth measurements may be insufficient to satisfy action-specific geometric constraints (Fig.~\ref{fig:intro}).

To bridge this gap, some approaches learn visuomotor mappings from robot demonstrations~\cite{kim2024openvla} or adapt pretrained agents through task-specific post-training~\cite{guo2026fastrua}. However, their data and computational requirements limit deployment in resource-constrained settings. Alternatively, training-free approaches leverage pretrained VLMs for online decision-making, yet repeated visual queries and replanning can incur substantial inference overhead.

Our key insight is that the visual evidence required for physical interaction depends on the intended action and target geometry. While semantic ambiguity may require additional observations, geometric discrepancies can often be resolved through spatial refinement using existing observations and execution feedback.

Motivated by this insight, we propose \textbf{Free-RUA}, a training-free robot-use agent that bridges semantic understanding and physical interaction through action-conditioned 3D grounding. Free-RUA integrates selective perception, geometric reasoning, and execution feedback into a perception--action loop.

Our main contributions are as follows.
\begin{enumerate}
\setlength{\itemsep}{0pt}
\item We propose a training-free perception mechanism that selectively acquires visual evidence based on action semantics and target geometry.

\item We develop a closed-loop 3D grounding mechanism that bridges visual localization and physical interaction through geometric reasoning and execution feedback.

\item Free-RUA achieves competitive performance without post-training, reducing mean episode time by 31.7\% on LIBERO relative to a strong post-trained agent and achieving at least 80\% success on LIBERO-PRO Object.
\end{enumerate}

\begin{figure*}[t]
\centering
\includegraphics[width=\textwidth]{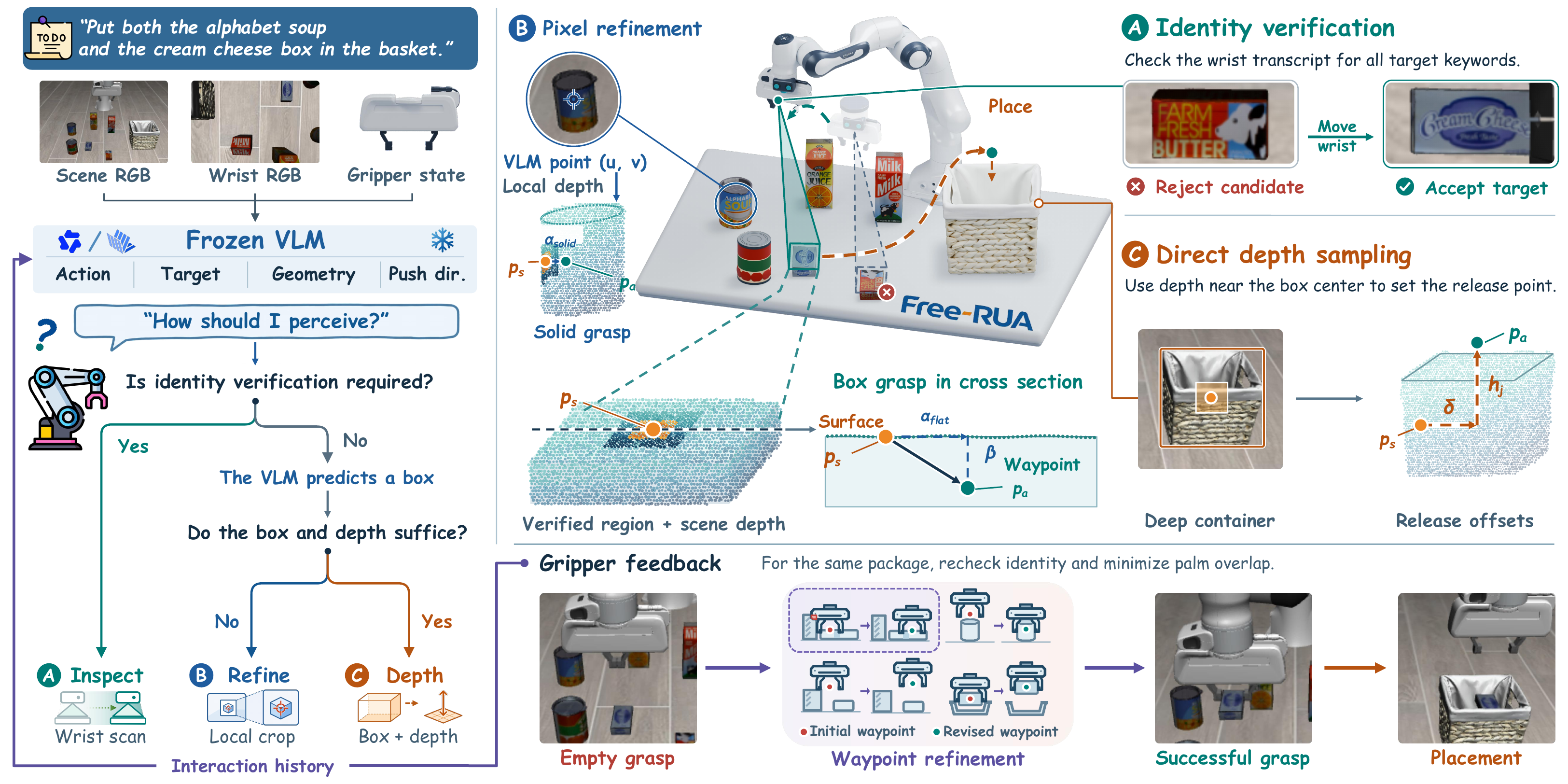}
\caption{\textbf{Overview of Free-RUA.} A frozen VLM predicts action semantics and target geometry to guide selective perception through (A) identity verification, (B) pixel refinement, or (C) direct depth sampling. Action-conditioned geometric reasoning transforms surface references $\pt p_s$ into executable 3D waypoints $\pt p_a$. Execution feedback guides waypoint refinement and updates the interaction history, closing the perception--action loop.}
\label{fig:overview}
\end{figure*}

\section{Related Work}
\textbf{Robot-Use Agents.}
Vision-language-action (VLA) models learn visuomotor policies from large-scale robot demonstrations~\cite{kim2024openvla}, yet their adaptation often requires substantial computational resources. Robot-use agents (RUAs) offer an alternative by leveraging pretrained models through software interfaces. Code as Policies~\cite{liang2023cap} generates executable control programs, while OpenRUA~\cite{chu2026openrua} directly invokes native robot tools. However, repeated model inference during perception and planning introduces considerable latency. Fast-RUA~\cite{guo2026fastrua} addresses this issue through 3D tools and post-training. Free-RUA instead pursues efficient robotic manipulation through training-free selective perception and geometric reasoning.

\textbf{Visual Grounding and Embodied Perception.}
Visual grounding associates language with visual entities through region selection~\cite{yang2023som}, keypoint identification~\cite{fang2024moka}, and iterative visual prompting~\cite{nasiriany2024pivot}. ReKep~\cite{huang2024rekep} extends grounding to manipulation through spatial constraints among semantic keypoints. Recent advances in active perception further enable robots to resolve visual ambiguity through viewpoint selection~\cite{apvlm,passive,liu2026activevla}. However, additional observations incur physical execution costs~\cite{lookact} and may offer limited benefits for geometric errors. Free-RUA jointly considers action semantics and target geometry to guide selective perception and 3D grounding.

\section{Free-RUA}

Free-RUA grounds each action in 3D without demonstrations or model updates (Fig.~\ref{fig:overview}). A frozen VLM specifies the intended interaction. A deterministic controller selects one of three observation strategies, computes a waypoint and uses execution feedback to guide retries.

\subsection{Action-Conditioned Perception}

Given a language instruction $L$, external and wrist images $I_t,W_t$, gripper state $s_t$, and interaction history $h_t$, the frozen VLM predicts
\begin{equation}
(a_t,q_t,g_t,\pt d_t)
=f_\theta(L,I_t,W_t,s_t,h_t),
\label{eq:semantic}
\end{equation}
where $a_t$ is the action (pick, place or push), $q_t$ the target description, $g_t$ the geometry class and $\pt d_t$ the push displacement, which is zero for picks and placements.

\textbf{Perception selection.}
For each feasible action, the controller first tests whether to verify identity ($V_t$). If not, it asks the VLM for a target box in the external image and tests whether the box and depth suffice for the action ($H_t$). The resulting policy is
\begin{equation}
o_t=
\begin{cases}
\mathrm{Inspect}, & V_t,\\
\mathrm{Depth}, & \neg V_t \land H_t,\\
\mathrm{Refine}, & \neg V_t \land \neg H_t.
\end{cases}
\label{eq:route}
\end{equation}

\begin{table*}[t]
\centering
\setlength{\aboverulesep}{1.2pt}
\setlength{\belowrulesep}{1.5pt}
\caption{LIBERO (20 trials per suite). Post-trained agents use released models or services. Among the nine methods sharing a controller, bold and underline mark the best and second-best values per backbone. Means include failures. We cap times at 300\,s and count all steps. See Appendices F and H.}
\label{tab:archive}
\footnotesize
\renewcommand{\arraystretch}{0.91}
\setlength{\tabcolsep}{1pt}
\begin{tabular*}{\textwidth}{@{\extracolsep{\fill}}lrrrrrrr@{}}
\toprule
 & \multicolumn{5}{c}{\textbf{Task performance}\,$\uparrow$}
 & \multicolumn{2}{c}{\textbf{Mean per trial}\,$\downarrow$}\\
\cmidrule(lr){2-6}\cmidrule(l){7-8}
Method & Spatial & Object & Long & Total & SR@300 (\%) & Time (s) & Steps\\
\midrule

\multicolumn{8}{c}{\textbf{\color[HTML]{304E67}Post-trained agents}}\\

Fast-RUA~\cite{guo2026fastrua}
& 14/20 & 17/20 & 8/20
& 39/60 & 65.0 & 124.31 & 253.37\\

PEAR~\cite{pear}
& 0/20 & 0/20 & 0/20 & 0/60
& 0.0 & 300.00 & 46.08\\

PyRUA-Coder 1.0~\cite{si2026pyrua}
& 2/20 & 16/20 & 7/20
& 25/60 & 41.7 & 118.00 & 294.15\\

\midrule

\multicolumn{8}{c}{\textbf{\color[HTML]{304E67}Qwen3.8-27B backbone}}\\

SoM, single view~\cite{yang2023som}
& 2/20 & 8/20 & \underline{2/20} & 12/60
& 20.0 & 114.78 & 1299.22\\

SoM, dual view~\cite{yang2023som}
& \underline{6/20} & \underline{10/20} & \underline{2/20} & \underline{18/60}
& \underline{30.0} & 111.21 & 1070.48\\

SoM + graph~\cite{yang2023som}
& 2/20 & 9/20 & \underline{2/20} & 13/60
& 21.7 & 116.16 & 1262.73\\

MOKA~\cite{fang2024moka}
& 1/20 & 2/20 & 0/20 & 3/60
& 5.0 & 124.69 & 1658.73\\

PIVOT~\cite{nasiriany2024pivot}
& 5/20 & 1/20 & 0/20 & 6/60
& 10.0 & 167.11 & 1578.87\\

ZoomClick~\cite{jiang2025zoomclick}
& 5/20 & 5/20 & 0/20 & 10/60
& 16.7 & 266.35 & 1539.83\\

ReKep~\cite{huang2024rekep}
& 2/20 & 4/20 & 0/20 & 6/60
& 10.0 & 177.42 & 1510.98\\

CaP~\cite{liang2023cap}
& 0/20 & 2/20 & \underline{2/20} & 4/60
& 6.7 & \textbf{9.35} & \textbf{223.62}\\

\rlap{\smash{\color[HTML]{E6F3F0}\rule[-2.4pt]{\textwidth}{8.6pt}}}%
\textbf{Free-RUA}
& \textbf{13/20} & \textbf{20/20} & \textbf{9/20}
& \textbf{42/60} & \textbf{70.0}
& \underline{84.89} & \underline{820.45}\\

\midrule

\multicolumn{8}{c}{\textbf{\color[HTML]{304E67}InternVL3.5-14B backbone}}\\

SoM, single view~\cite{yang2023som}
& 3/20 & \underline{11/20} & 1/20
& 15/60 & 25.0 & 71.74 & 1500.85\\

SoM, dual view~\cite{yang2023som}
& 2/20 & \underline{11/20} & \underline{3/20}
& \underline{16/60} & \underline{26.7}
& 74.32 & 1467.78\\

SoM + graph~\cite{yang2023som}
& 3/20 & 8/20 & 2/20 & 13/60
& 21.7 & 76.63 & 1514.05\\

MOKA~\cite{fang2024moka}
& 0/20 & 2/20 & 0/20 & 2/60
& 3.3 & 83.70 & 1760.55\\

PIVOT~\cite{nasiriany2024pivot}
& 1/20 & 1/20 & 0/20 & 2/60
& 3.3 & 88.46 & 1393.95\\

ZoomClick~\cite{jiang2025zoomclick}
& \underline{6/20} & 7/20 & 0/20
& 13/60 & 21.7 & 117.90 & 1488.53\\

ReKep~\cite{huang2024rekep}
& 0/20 & 2/20 & 0/20 & 2/60
& 3.3 & 91.62 & 1681.55\\

CaP~\cite{liang2023cap}
& 0/20 & 8/20 & 2/20 & 10/60
& 16.7 & \textbf{5.47} & \textbf{159.27}\\

\rlap{\smash{\color[HTML]{E6F3F0}\rule[-2.4pt]{\textwidth}{8.6pt}}}%
\textbf{Free-RUA}
& \textbf{11/20} & \textbf{19/20} & \textbf{4/20}
& \textbf{34/60} & \textbf{56.7}
& \underline{50.75} & \underline{1034.42}\\

\bottomrule
\end{tabular*}
\end{table*}

\textbf{Semantic verification.}
$V_t$ holds for a flat-package pick if identifying words remain after removing generic packaging terms. The robot moves its wrist to inspect candidates extracted from the external depth image. The VLM transcribes each wrist crop without the target description. We use the external box center of the first candidate whose transcript contains all identifying words (A). If none matches, the agent replans without grasping.

\textbf{Spatial localization.}
$H_t$ holds only for rim grasps with valid boundary depth or placements on flat supports or in deep containers with sufficient central depth coverage (C). Otherwise, the VLM selects a pixel in an enlarged crop (B). We map it back to the external image for depth sampling.

\subsection{Geometry-Aware 3D Grounding}

A depth measurement locates a visible surface. The gripper may need to reach beyond it to enclose an object or stay above it to clear a rim.

\textbf{Surface-to-waypoint transformation.}
For solid grasps and direct depth-based placement in deep containers, we map a surface reference $\pt p_s$ to a nominal gripper waypoint
\begin{equation}
\pt p_a=\pt p_s+\lambda_a\pt e+\eta_a\pt k,
\label{eq:release}
\end{equation}
where $\pt e$ points horizontally away from the camera toward the target and $\pt k$ points upward. The controller enforces motion limits and lowers the gripper further for grasps.

\textbf{Grasp grounding.}
We back-project depth-consistent samples near the verified box center or refined pixel and take their coordinate-wise median as $\pt p_s$. With too few samples, we back-project the seed using its neighborhood median depth. The offset $(\lambda_a,\eta_a)=(\alpha,-\beta)$ moves the gripper inward to enclose the object. For flat or thin objects, a smaller inward shift and a downward offset let the fingers reach past the top face. For other solids, $\beta=0$.

\textbf{Placement grounding.}
For placement, branch C back-projects the box center using the median depth of its central region. For a deep container, we shift this reference inward by $\lambda_a=\delta$ and upward by $h_j$ (Fig.~\ref{fig:overview}C). After $j$ consecutive failed descents, the vertical offset is $\eta_a=\min(h_0+j\Delta h,h_{\max})$. For a flat support, we subtract any stored horizontal rim-to-center offset. If central depth is insufficient, branch B adds only vertical clearance to the refined landing point for either destination. For compartments, we also shift the point toward the camera.

\textbf{Rim grasps and pushes.}
For a hollow vessel, branch C uses a low depth quantile near the rim and estimates the offset to the center at that depth. For a push, the controller uses the back-projected contact and $\pt d_t$.

\begin{figure*}[!t]
\centering
\includegraphics[width=\textwidth]{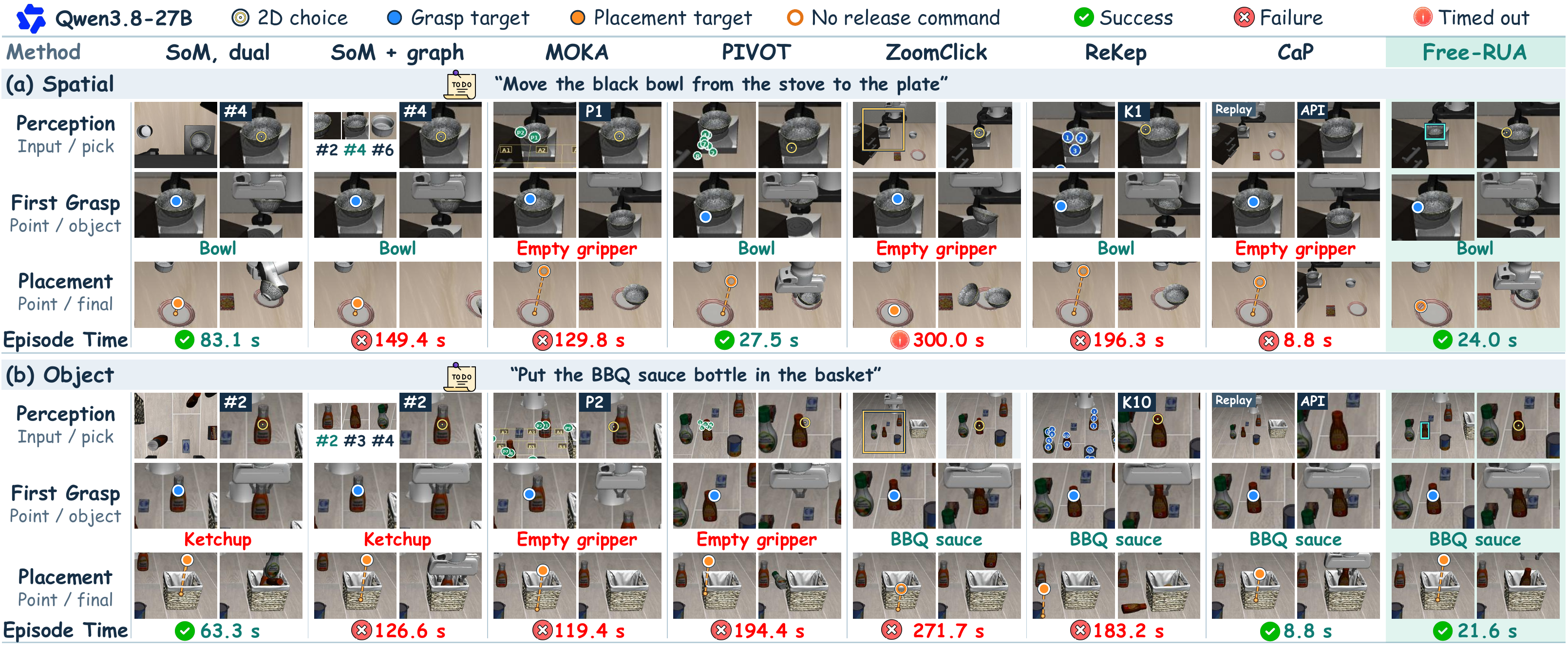}
\caption{Archived Qwen trajectories for eight methods from matched starts. Each column shows the input and 2D choice, first grasp and object held, then placement target and final scene. CaP uses a pose API and its views are replays. Blue and orange dots mark grasp and placement targets. Open circles indicate no release command. Times and outcomes cover the recorded episodes.}
\label{fig:trajectories}
\end{figure*}

\subsection{Execution-Guided Spatial Refinement}

Gripper aperture and motion status distinguish an empty grasp from an obstruction. The planner receives this feedback at the next decision.

\textbf{Geometric contact optimization.}
If the planner requests the same verified package after an empty grasp, we recheck its identity and recompute the nominal waypoint $\pt p_0$. We sample candidates $\mathcal C$ from the upper half of the depth points in the verified box and minimize palm interference:
\begin{equation}
\pt p^\star \in
\underset{\textstyle\pt p\in\mathcal C\cup\{\pt p_0\}}
{\arg\min}
\sum_{s\in\mathcal S}
\left|\mathcal X\cap\mathcal V_s(\pt p)\right|,
\label{eq:optimization}
\end{equation}
where $\mathcal X$ contains scene points outside the initial palm and $\mathcal V_s(\pt p)$ is the swept palm volume for segment $s$. The set $\mathcal S$ includes descent and, when present, pre-descent. We keep $\pt p_0$ unless the overlap count strictly decreases. Among tied minimizers that improve on $\pt p_0$, we choose the one nearest the median of the upper samples.

\textbf{Feedback-driven correction.}
After an empty grasp of an ordinary solid, we lower the next target. Blocked approaches to solids trigger upward and lateral shifts. For rim grasps, we try a different boundary point. Blocked placement descents increase vertical clearance.

\section{Experiments}
\subsection{Experimental Setup}

\textbf{Benchmarks and evaluation.}
We evaluate Free-RUA on LIBERO~\cite{liu2023libero} and LIBERO-PRO~\cite{zhou2025liberopro} using a simulated Franka Panda manipulator. Specifically, we select the LIBERO Spatial, Object, and Long suites, each comprising 10 tasks with two fixed initial states (0 and 1), yielding 60 trials per method. To assess generalization, we additionally evaluate on LIBERO-PRO Object across four perturbation categories, totaling 80 trials per backbone. Task success is verified by the simulator within a 300\,s execution time limit.

\textbf{Models and baselines.}
We employ Qwen3.8-27B~\cite{qwen} and InternVL3.5-14B~\cite{intern} as frozen vision-language model (VLM) backbones. To evaluate different strategies for grounding high-level decisions in 3D actions, Free-RUA and eight baselines share a common motion controller. Existing independent RUAs~\cite{via,chu2026openrua,k1,chen2026showharness} retain their original architectures and execution pipelines, with substituted VLM backbones and necessary adaptations for the Franka Panda platform. Post-trained baselines~\cite{guo2026fastrua,pear,si2026pyrua} are evaluated using their released checkpoints or services.

\subsection{Main Results}

\textbf{Overall performance.}
Free-RUA leads training-free methods across all suites and backbones (Table~\ref{tab:archive}). On Qwen, it achieves 70.0\% success versus Fast-RUA's 65.0\%, with 31.7\% lower mean episode time.

In Fig.~\ref{fig:trajectories}(a), Free-RUA accounts for the rim-to-center offset to align the bowl with the plate. In (b), ZoomClick and ReKep lift the correct bottle but fail to place it. Free-RUA uses depth to release it above the basket opening.

\textbf{Execution efficiency.}
Mean episode duration encompasses VLM inference, camera motion, and robot control. Because early failures can artificially deflate this metric, we evaluate cumulative task successes across varying time budgets.

\begin{figure}[!ht]
\centering
\includegraphics[trim=0 20 0 11,clip,width=\columnwidth]{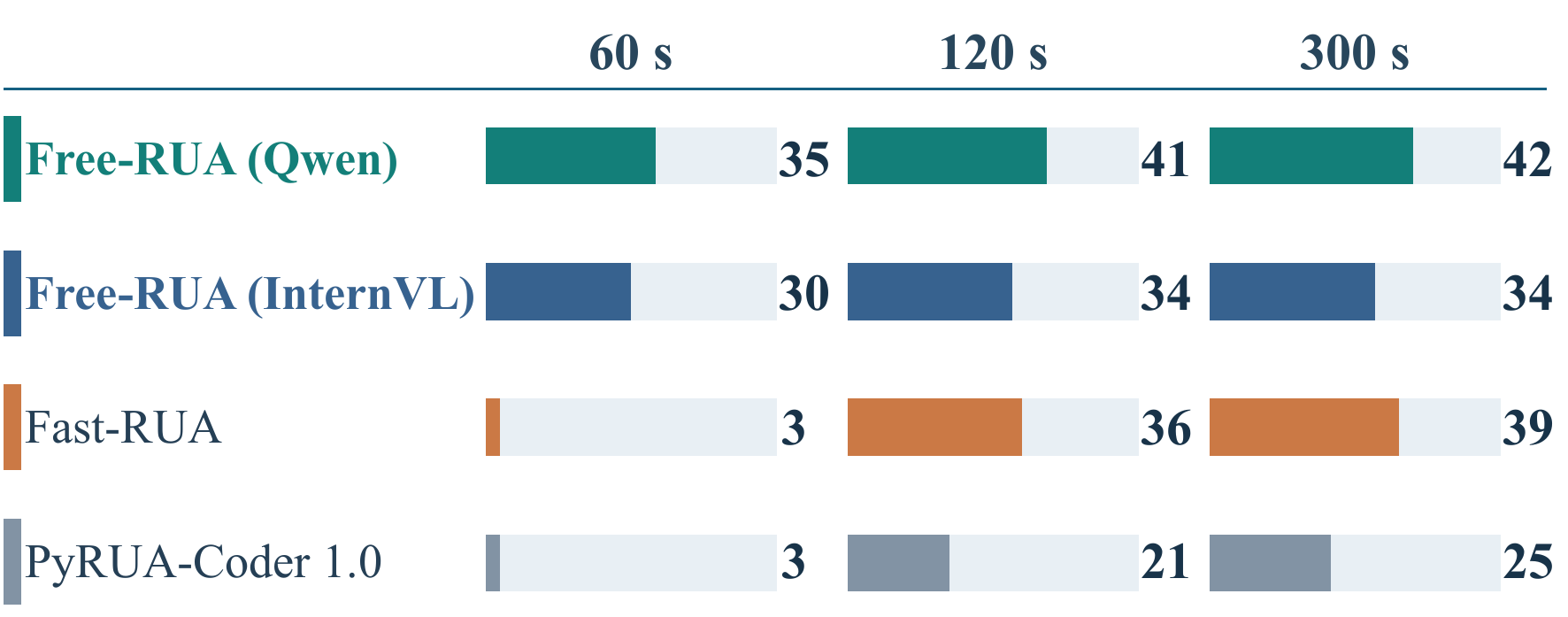}
\caption{Cumulative task successes out of 60 trials across varying time budgets.}
\label{fig:time}
\end{figure}

As shown in Fig.~\ref{fig:time}, Free-RUA succeeds in 35 trials within 60\,s on Qwen, compared with only 3 for Fast-RUA. Although this margin narrows as the time budget increases, the advantage of Free-RUA remains substantial under stringent execution deadlines. These results indicate that selective perception and geometric grounding effectively curtail redundant visual queries and costly motion retries.

\begin{figure}[!ht]
\centering
\includegraphics[width=\columnwidth]{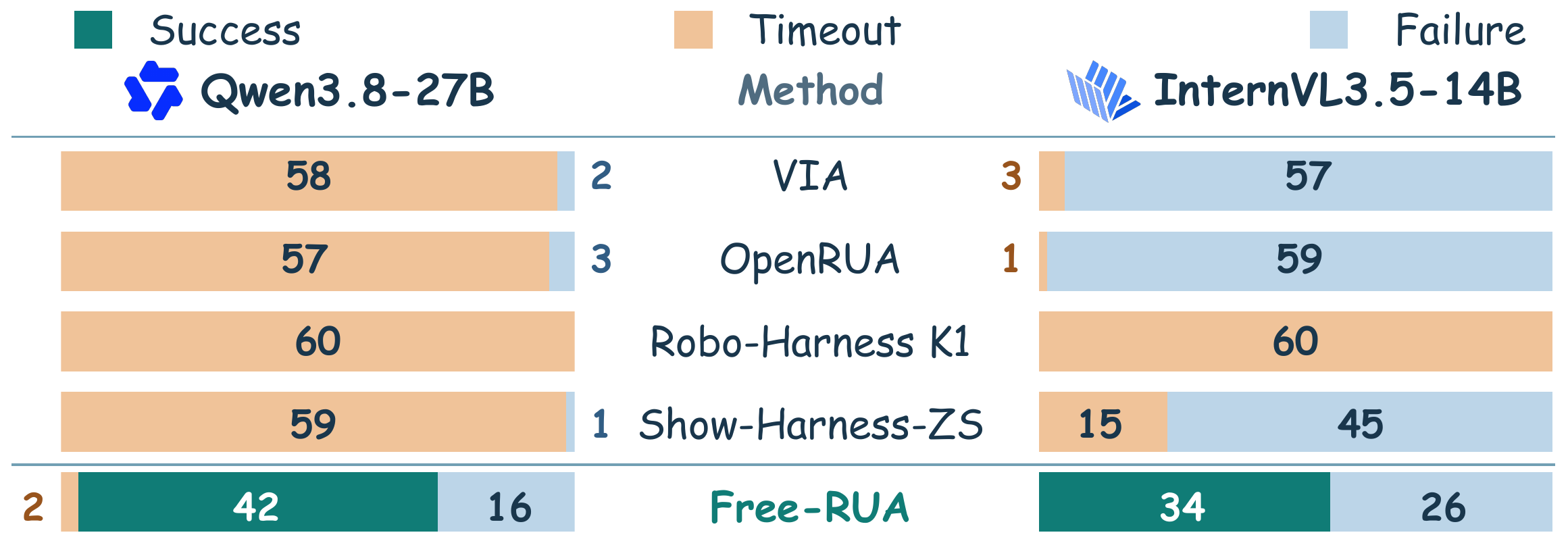}
\caption{Outcome distributions across 60 trials per method and backbone. Failure denotes an unsuccessful episode that terminates prior to the 300\,s time limit.}
\label{fig:systems}
\end{figure}

\textbf{Comparison with independent RUAs.}
As shown in Fig.~\ref{fig:systems}, none of the four independent RUAs~\cite{via,chu2026openrua,k1,chen2026showharness} completes a task in our Franka Panda evaluation. Most Qwen episodes exceed the time limit, whereas three of the four agents predominantly terminate prematurely with InternVL. These divergent failure modes suggest that both execution efficiency and reliable interaction with robot interfaces are critical for successful manipulation.

\begin{table}[htbp]
\centering
\caption{Task successes on LIBERO-PRO Object across 10 tasks (two initial states per task) under each perturbation.}
\label{tab:pro}
{\footnotesize\setlength{\tabcolsep}{1pt}\renewcommand{\arraystretch}{1.08}
\begin{tabular*}{\columnwidth}{@{\extracolsep{\fill}}lrr@{}}
\toprule
Perturbation & Qwen3.8-27B & InternVL3.5-14B\\
\midrule
Position swap & 20/20 & 18/20\\
Rephrased instruction & 18/20 & 18/20\\
Changed target & 17/20 & 17/20\\
Modified objects & 12/20 & 11/20\\
\midrule
Overall & 67/80 & 64/80\\
\bottomrule
\end{tabular*}\par}
\end{table}

\subsection{Generalization on LIBERO-PRO}
We evaluate the generalization capability of Free-RUA across four perturbation categories on LIBERO-PRO Object~\cite{zhou2025liberopro}. As summarized in Table~\ref{tab:pro}, Free-RUA achieves overall success rates of 83.8\% and 80.0\% with Qwen and InternVL, respectively. Both backbones generalize to variations in object placement, instruction phrasing, and target identity. In contrast, modifications to object size or appearance incur the largest performance degradation, suggesting that adapting grasp geometry to unfamiliar physical attributes remains challenging.

\subsection{Ablation}
\begingroup
\setlength{\intextsep}{6pt plus 1pt minus 1pt}
We investigate the individual contributions of action-conditioned geometry, selective perception and execution feedback using the same tasks and initial states as Table~\ref{tab:archive}.

\begin{table}[!ht]
\centering
\caption{Geometry and feedback on 60 trials per backbone. $\Delta$ denotes the change in successes relative to Free-RUA.}
\label{tab:geometry}
{\footnotesize
\setlength{\tabcolsep}{2pt}
\renewcommand{\arraystretch}{1.00}
\begin{tabular*}{\columnwidth}{@{\extracolsep{\fill}}lrrrr@{}}
\toprule
 & \multicolumn{2}{c}{Qwen} & \multicolumn{2}{c}{InternVL}\\
\cmidrule(lr){2-3}\cmidrule(l){4-5}
Method & Success & $\Delta$ & Success & $\Delta$\\
\midrule
\multicolumn{5}{@{}l}{\emph{Geometric baselines}}\\
Generic projection & 17/60 & $-25$ & 13/60 & $-21$\\
Local point cloud & 39/60 & $-3$ & 34/60 & $0$\\
\midrule
\multicolumn{5}{@{}l}{\emph{Action-conditioned geometry}}\\
w/o Grasp offset & 31/60 & $-11$ & 28/60 & $-6$\\
w/o Rim compensation & 38/60 & $-4$ & 25/60 & $-9$\\
w/ Fixed release offset & 27/60 & $-15$ & 23/60 & $-11$\\
\midrule
\multicolumn{5}{@{}l}{\emph{Execution feedback}}\\
w/o Retry correction & 36/60 & $-6$ & 28/60 & $-6$\\
\midrule
\textbf{Free-RUA} & \textbf{42/60} & -- & \textbf{34/60} & --\\
\bottomrule
\end{tabular*}\par}
\end{table}

As shown in Table~\ref{tab:geometry}, local point clouds provide a strong geometric baseline. To isolate the contribution of action-conditioned offsets, we retain the same surface estimator while removing grasp offsets, resulting in 11 and six fewer successful trials on Qwen and InternVL, respectively. Fixed release offsets cause the largest degradation among individual geometric interventions, highlighting the importance of adapting manipulation waypoints to destination geometry. Controlled release experiments further show that jointly adjusting horizontal position and vertical clearance increases successful placements from 2 to 13 out of 20 held states (Appendix E).

\begin{table}[!ht]
\centering
\caption{Observation policies on 60 matched trials. Calls and time include failures. The first three policies omit wrist inspection.}
\label{tab:views}
{\centering\footnotesize\setlength{\tabcolsep}{1pt}\renewcommand{\arraystretch}{1.00}
\begin{tabular*}{\columnwidth}{@{\extracolsep{\fill}}lrrrrrr@{}}
\toprule
\multicolumn{1}{c}{} & \multicolumn{3}{c}{Qwen} & \multicolumn{3}{c}{InternVL}\\
\cmidrule(lr){2-4}\cmidrule(l){5-7}
Policy & Success & Calls & Sec. & Success & Calls & Sec.\\
\midrule
Box and depth & 34 & 20.6 & 89.4 & 21 & 29.0 & 63.2\\
Always refine & 19 & 44.6 & 150.7 & 19 & 46.9 & 77.8\\
Selective refinement & 42 & 20.8 & 82.1 & 28 & 30.9 & 58.7\\
\midrule
No point refinement & 36 & 22.1 & 87.3 & 29 & 25.2 & 54.8\\
Unused point query & 43 & 27.6 & 89.4 & 31 & 34.8 & 56.0\\
\midrule
\textbf{Free-RUA} & 42 & 22.5 & 84.9 & 34 & 26.7 & 50.8\\
\bottomrule
\end{tabular*}\par}
\end{table}

Beyond geometric grounding, we examine whether additional visual evidence is always beneficial. With wrist inspection disabled, selective refinement outperforms both box-based grounding and unconditional refinement on both backbones (Table~\ref{tab:views}). These results suggest that additional visual queries are most beneficial when the available geometric evidence is insufficient. Unconditional refinement can discard reliable boundary information while introducing unnecessary inference overhead.

\begin{table}[!ht]
\centering
\caption{Identity verification and contact revision on 20 matched Object trials. Calls are per-episode means.}
\label{tab:identity}
{\footnotesize\setlength{\tabcolsep}{1pt}\renewcommand{\arraystretch}{1.08}
\begin{tabular*}{\columnwidth}{@{\extracolsep{\fill}}lrrrr@{}}
\toprule
 & \multicolumn{2}{c}{Qwen} & \multicolumn{2}{c}{InternVL}\\
\cmidrule(lr){2-3}\cmidrule(l){4-5}
Policy & Success & Calls & Success & Calls\\
\midrule
Static crops & 15 & 46.45 & 13 & 49.50\\    
No wrist inspection & 18 & 12.70 & 16 & 17.15\\
No contact revision & 18 & 12.70 & 15 & 17.90\\
No extra cues & 18 & 10.90 & 18 & 13.10\\
\midrule
\textbf{Free-RUA} & \textbf{20} & \textbf{8.15} & \textbf{19} & \textbf{11.20}\\
\bottomrule
\end{tabular*}\par}
\end{table}

For visually similar objects, wrist inspection provides discriminative details unavailable in static crops, reducing mean VLM calls by over 75\% on both backbones (Table~\ref{tab:identity}). However, correct identification alone does not guarantee a feasible grasp. With wrist inspection retained, contact revision recovers two additional successes on Qwen and four on InternVL. More broadly, disabling geometric retry correction reduces successful trials by six on each backbone (Table~\ref{tab:geometry}), demonstrating the complementary roles of semantic verification and execution-guided spatial refinement.
\par\endgroup

\subsection{Inference Efficiency}

\begin{table}[htbp]
\centering
\caption{Mean VLM calls and duration on trials in which both policies succeed. Free-RUA is faster in 12/15 Qwen and 11/13 InternVL pairs.}
\label{tab:matched}
{\footnotesize\setlength{\tabcolsep}{1pt}\renewcommand{\arraystretch}{1.08}
\begin{tabular*}{\columnwidth}{@{\extracolsep{\fill}}lrrrr@{}}
\toprule
 & \multicolumn{2}{c}{Qwen (15 pairs)} & \multicolumn{2}{c}{InternVL (13 pairs)}\\
\cmidrule(lr){2-3}\cmidrule(l){4-5}
Policy & Calls & Time (s) & Calls & Time (s)\\
\midrule
Generic projection & 24.40 & 95.54 & 19.38 & 45.32\\
\textbf{Free-RUA} & \textbf{10.47} & \textbf{40.92} & \textbf{9.00} & \textbf{21.02}\\
\bottomrule
\end{tabular*}\par}
\end{table}

\begin{figure}[htbp]
\centering
\includegraphics[width=\columnwidth]{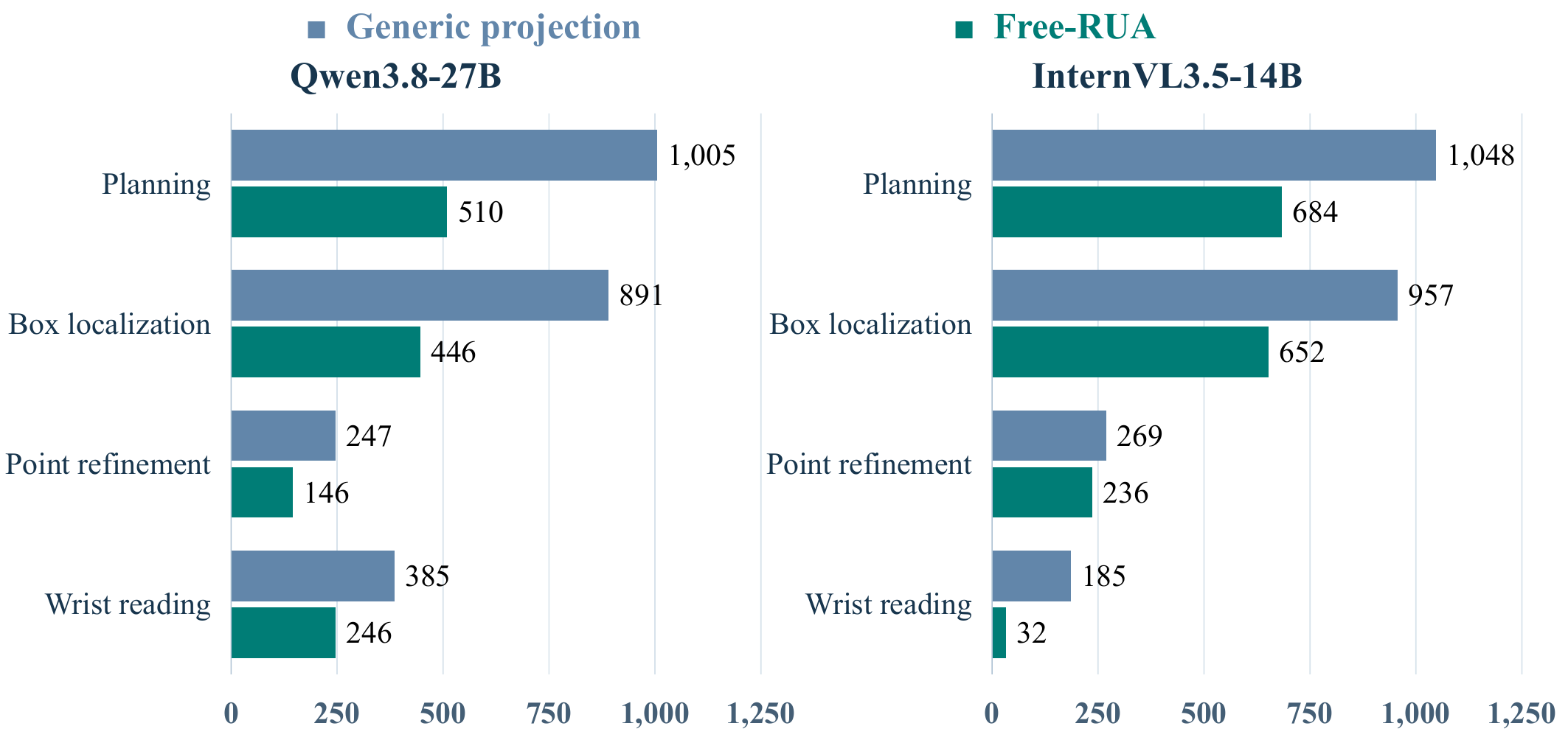}
\caption{Breakdown of recorded VLM calls by stage across 60 matched trials under identical observation rules.}
\label{fig:stages}
\end{figure}

To control for the effect of early failures, we conduct a paired comparison on trials in which both Free-RUA and generic projection succeed. As shown in Table~\ref{tab:matched}, Free-RUA reduces mean episode duration by more than half on both backbones while requiring substantially fewer VLM calls.

Figure~\ref{fig:stages} shows that planning and box localization account for 79.7\% and 78.2\% of the reduction in recorded calls on Qwen and InternVL, respectively. Since both policies follow identical observation rules, these savings suggest that improved geometric grounding reduces repeated planning and localization by avoiding failed motions.

Furthermore, redundant point queries increase mean episode duration by approximately 5\,s without consistent improvements in task success (Table~\ref{tab:views}). These findings highlight the complementary contributions of selective visual querying and reduced execution retries to overall efficiency.

\begin{figure}[!ht]
\centering
\includegraphics[width=\columnwidth]{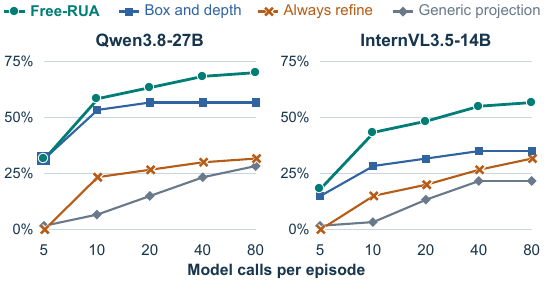}
\caption{Cumulative success rates as a function of the VLM call budget across 60 trials per backbone.}
\label{fig:budget}
\end{figure}

As shown in Fig.~\ref{fig:budget}, Free-RUA achieves higher success rates under constrained VLM call budgets. Although box-based grounding performs competitively at low call budgets, its performance saturates rapidly. In contrast, selective perception enables Free-RUA to leverage additional observations when necessary, achieving a more favorable trade-off between inference efficiency and task success.

\subsection{Robustness to Depth Errors}

\begin{figure}[htbp]
\centering
\includegraphics[width=\columnwidth]{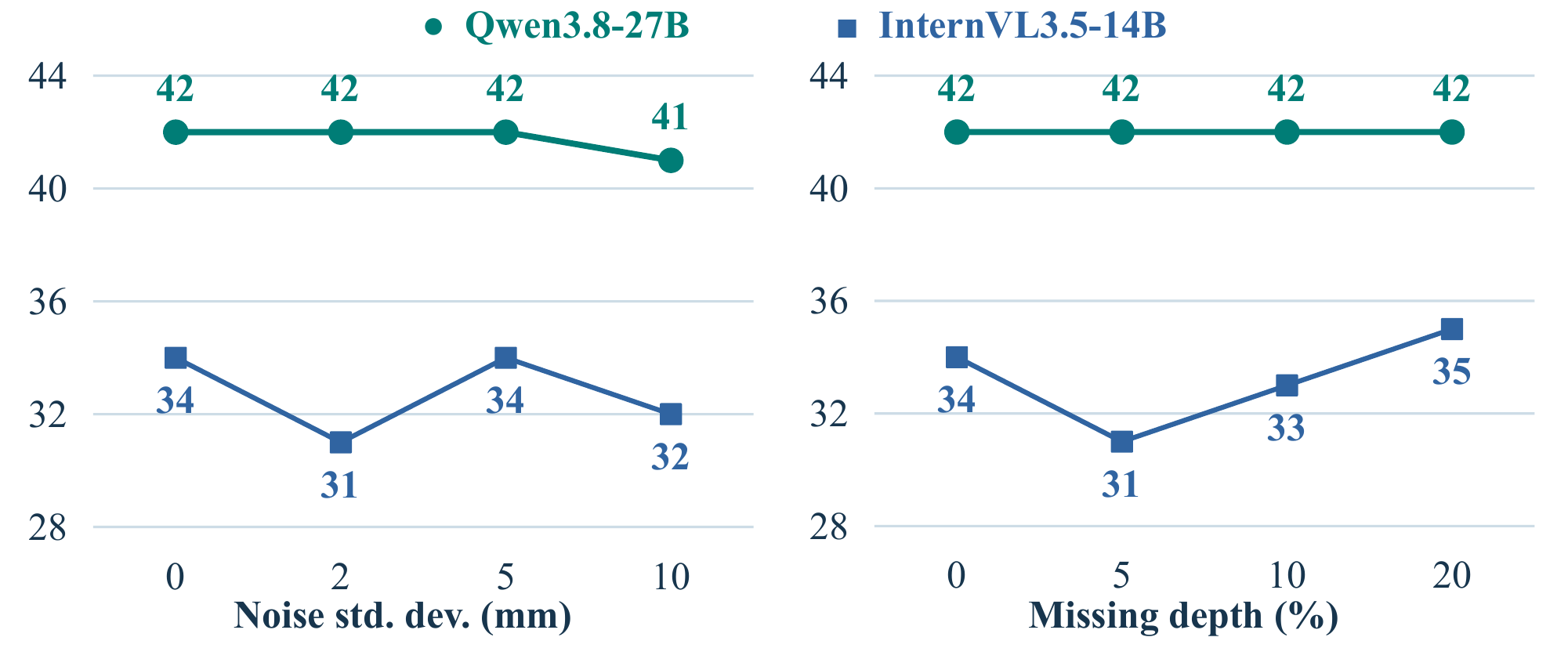}
\caption{Number of successful trials out of 60 under Gaussian depth noise (left) and random pixel dropout (right). Zero indicates unmodified depth inputs.}
\label{fig:depth}
\end{figure}

We further evaluate the robustness of Free-RUA under Gaussian depth noise and random depth dropout. As illustrated in Fig.~\ref{fig:depth}, success counts remain within 3 trials of the unperturbed baseline across all six perturbation settings. This stability may be attributed to local depth aggregation, which leverages neighboring measurements to suppress isolated depth errors. Nevertheless, robustness under systematic depth bias and extensive occlusion remains unexplored.

\section{Conclusion}

We presented Free-RUA, a training-free robot-use agent that bridges 2D visual grounding and executable 3D manipulation. Our key insight is that the geometric requirements of each action determine what visual evidence is needed. By integrating selective perception, geometric reasoning and execution feedback, Free-RUA achieves competitive performance and efficient execution without post-training. Future work will extend this approach to more diverse object geometries, long-horizon manipulation and real-world deployment.


\raggedbottom
\renewcommand{\appendixname}{Appendices}
\appendix
\setcounter{equation}{0}
\renewcommand{\theHequation}{supp.\arabic{equation}}
\renewcommand{\theequation}{S\arabic{equation}}
\newcommand{\capline}[2]{\par\smallskip\noindent{\footnotesize\textbf{#1.} #2\par}\smallskip}
\newcommand{\head}[1]{\par\smallskip\noindent\textbf{#1.} }
\section{Observation policy and model interface}
Figure~\ref{fig:intro} uses a Qwen crop and prediction from Object task 0, start 0. The robot pose and ray are schematic. Figure~\ref{fig:overview} illustrates alternative decisions. The package and basket come from Object task 1, start 1. Mesh samples illustrate shape in both figures. The controller uses observed depth without reconstructing complete objects.
Sections A--B describe perception and control. Sections C--E report paired interventions, identity checks and release replays. Section F details the evaluation protocols and baseline adaptations. Section G analyzes inference cost and depth robustness. Section H covers the agents in Fig.~\ref{fig:systems}.

\subsection{What the model receives}
The planner sees external and wrist images, in order, with the instruction, gripper state, completed subgoals and recent actions and outcomes. Empty histories use \emph{none}. Aperture is rounded only in the prompt.

The same frozen model plans, localizes and transcribes. Each response must match its JSON schema. Invalid or truncated responses fail the request. A failed decision returns feedback without executing the requested manipulation, although inspection may already have moved the wrist.

\par\smallskip\noindent\begin{minipage}{\columnwidth}
\capline{Table S1a}{Outputs of the frozen model by request type.}
{\small\centering
\begin{tabular}{@{}lp{.68\columnwidth}@{}}
\toprule
Stage & Output and constraints\\
\midrule
Plan & Action, target (3--180 characters), one of six geometries and a 3D push vector.\\
Coarse & One box in left, top, right, bottom order with positive width and height.\\
Fine & A crop-relative contact or landing point $(x,y)$.\\
Read & Transcription (0--150 characters).\\
\bottomrule
\end{tabular}\par}
\end{minipage}\par

\par\smallskip\noindent\begin{minipage}{\columnwidth}
\capline{Table S1b}{Inference and feasibility settings.}
{\small\centering
\begin{tabular*}{\columnwidth}{@{\extracolsep{\fill}}ll@{}}
\toprule
Setting & Value\\
\midrule
Action / outcome history & 2 actions / up to 4 outcomes\\
Image size & $448\times448$ pixels\\
Temperature / token limit & 0 / 128, no extended thinking\\
Coordinate range & Integers $[0,U]$, $U=1000$\\
Holding interval & $(4,72)$ mm\\
Maximum push & 100 mm\\
\bottomrule
\end{tabular*}\par}
\end{minipage}\par\smallskip

\head{Action feasibility}
After closure, an aperture in the holding interval indicates a grasp and prompts the planner to place. An aperture at or below the lower bound indicates an empty grasp. The action schema and a separate guard prevent release with an empty gripper. Only pushes use a nonzero displacement vector.

\head{Subgoal bookkeeping}
An error-free transition from holding to empty records a placement. The next plan checks for remaining objects outside the destination. The environment determines success independently.
\subsection{Decision procedure}
\noindent Inspection starts from depth proposals. Only the other branches request a semantic box from the VLM. The controller applies the following tests in order.

\capline{Algorithm S1}{One high-level decision. A failed inspection returns to the planner without a grasp.}
{\small
\hrule\smallskip
\noindent \textbf{1. Plan.} Infer gripper state. Request action $a$, target $q$, geometry $g$ and push displacement. Check feasibility and extract identifying words $W$ from $q$.\\
\textbf{2. Inspect (A).} For a flat-package pick with nonempty $W$, visit valid depth proposals in ascending order of their center height in world coordinates. Break ties by larger component area. Approach with open fingers. Skip failed approaches and crops outside the wrist view. Read each wrist crop. At the first match for all words in $W$, pass the external box center to step 5. If none matches, return failure.\\
\textbf{3. Locate.} Request an external target box. Try boundary depth for a rim grasp or central depth for placement on a flat support or in a deep container. If valid, compute the waypoint directly (C) and go to step 6. Otherwise continue to step 4.\\
\textbf{4. Refine (B).} Request a pixel in the enlarged crop and map it back to the external image.\\
\textbf{5. Lift.} Compute the nominal waypoint from external depth. After an empty grasp, test alternative contacts only if the same package passes verification again (Appendix B).\\
\textbf{6. Execute.} Pass the target to the shared controller, check the gripper, and update offsets, failure counters, feedback and completed subgoals. Stop on native termination or budget exhaustion.
\par\smallskip\hrule}
\subsection{What the prompt contributes}
The planner specifies the six shape categories, examples of each and canonical phrases for alphabet soup, tomato sauce, cream cheese, ketchup, BBQ sauce and salad dressing. It includes a color distinction between soup and tomato sauce when both are requested. The grounder can append a separate appearance hint for these categories during a pick. The cue ablation disables this latter text in both coarse and fine queries. The planner and geometry vocabulary stay fixed.

For label reading, we extract lowercase alphabetic tokens. We remove \emph{box, bottle, can, package, carton} and \emph{wrapper} from the target. We ask the model to transcribe the candidate without telling it the target. A match requires every remaining target word in the transcript. We neither stem words nor match synonyms. A phrase with no remaining words follows the ordinary box path.

\section{From camera samples to control}
\subsection{Coordinate conventions}
For a crop spanning $[l,r)$, let $x$ be the predicted horizontal coordinate and $U$ the upper limit of its normalized range. The corresponding image coordinate is
\begin{equation}
 u=l+(r-l-1)x/U.
\end{equation}
The same mapping applies vertically. For an axis of length $N$ and box endpoints $a,b$, set the crop span to $s=\min(N,\lceil\max(\rho N,\lambda(b-a))\rceil)$. Clip its origin $\lfloor(a+b+1-s)/2\rfloor$ to $[0,N-s]$ and resize with Lanczos interpolation. Static inspection preserves the aspect ratio by padding the same crop.

\head{Depth proposals}
We back-project finite positive depths in meters and bin heights below the end effector. The support height $z_s$ is the median in a band about the modal bin, provided the band contains enough of the $N_z$ samples in the search interval.

We scale the median absolute deviation in a band about $z_s$ to obtain a margin bounded below by machine epsilon. We retain points above this margin relative to $z_s$ and below the tool. After binary opening we reject boundary components and those lacking central depth. Adjacent objects can merge.

\head{Wrist region}
Before grasping, we project the candidate center into the wrist view and skip points behind the camera or outside the image. We clip, pad and resize the crop and submit it in both orientations. The original external depth supplies the grasp geometry.

\head{Depth support}
A rim patch needs one valid depth sample. A box center needs a valid fraction of at least $\tau$ in its central region. For solid grasps, we filter nearby in-box depths against the seed patch median, back-project the retained samples and take their coordinate-wise median. With too few samples, we lift the seed using its patch median. An empty seed patch fails localization.

\par\smallskip\noindent\begin{minipage}{\columnwidth}
\capline{Table S2a}{Image and depth parameters. Lengths default to mm. $Q_p$ denotes the $p$th percentile.}
{\small\centering
\begin{tabular*}{\columnwidth}{@{\extracolsep{\fill}}ll@{}}
\toprule
Parameter & Value\\
\midrule
Crop scales $(\rho,\lambda)$ & $(0.35,1.6)$\\
Wrist radius / rotations & 89 px / $0^\circ,90^\circ$\\
Support search below tool & 55--550\\
Bin width / band radius & 5 / 7\\
Minimum support count & $\max(20,\lfloor 0.2N_z\rfloor)$\\
Deviation multiplier & $3\times1.4826$\\
Opening / connectivity & One $3\times3$ pass / 4\\
Patch / depth lower bound & $7\times7$ px / $>50$\\
Central span / valid fraction $\tau$ & 30\% per axis / 25\%\\
Solid radii per box axis & 45\%, clipped to 6--20 px\\
Depth tolerance / min. count & 30 / 9\\
Thin criterion & $Q_{90}-Q_{10}<25$ in height\\
Rim depth / bound per axis & $Q_{25}$ / 75\\
Rim sequence $(x,y)$ & $(0.08,0.40)$, $(0.92,0.40)$\\
  & $(0.50,0.88)$, $(0.50,0.14)$\\
\bottomrule
\end{tabular*}\par}
\end{minipage}\par\smallskip

\head{Worked crop mapping}
In a separate soup-can trial, $(502,492)$ in crop $[34,191)\times[135,292)$ maps to $(112.312,211.752)$ by Eq.~(S1). We round only the sampling window center.
\subsection{Waypoints and feedback}
\begin{table}[!htbp]
\par\smallskip\noindent\begin{minipage}{\columnwidth}
\capline{Table S2b}{Nominal waypoint offsets in mm before controller adjustments. Positive horizontal values point away from the camera. G denotes the generic baseline.}
{\small\centering
\begin{tabular}{@{}lrr@{}}
\toprule
Target & Horizontal & Vertical\\
\midrule
Solid grip & $+18$ & 0\\
Flat or thin grip & $+8$ & $-5$\\
Rim grip & selected rim & 0\\
Basket release & $+82$ & $+120$\\
Flat support & $-\mathbf r$ & $+30$\\
Compartment & $-35$ & $+150$\\
Other release & 0 & $+50$\\
Generic release (G) & 0 & $+50$\\
\bottomrule
\end{tabular}\par}
\end{minipage}\par
\end{table}
Flat packages and solids with little height variation use the thin-object offsets. We estimate the bounded rim-to-center vector $\mathbf r$ at rim depth. Only C uses the horizontal offsets for baskets and flat supports. For these targets, B adds vertical clearance alone. Compartment targets shift toward the camera.

\head{Controller convention}
The controller enforces workspace and height limits and adds a grasp descent. Inspection stops before descent. Release height is relative to the surface reference, without fitting a rim plane.

\head{Geometric recovery}
For ordinary solids, an empty grasp lowers the next grasp target. Repeated misses cancel the inward shift. A blocked approach raises the target and cycles through lateral shifts. Rim retries use a different boundary point and lower the target after an empty grasp.

\par\smallskip\noindent\begin{minipage}{\columnwidth}
\capline{Table S2c}{Motion and recovery settings. Distances are in mm. Paired clearances follow pick / place order.}
{\small\centering
\begin{tabular*}{\columnwidth}{@{\extracolsep{\fill}}ll@{}}
\toprule
Parameter & Value\\
\midrule
Additional pick descent & 20\\
Approach / retreat & 120, 150 / 150, 120\\
Substeps per waypoint & Up to 80\\
Tolerance (transit / other) & 13 / 9\\
Empty (drop per retry / cap) & 6 / 18\\
Remove horizontal shift & Empty grasp, retry 2 onward\\
Blocked (rise per retry / cap) & 8 / 24\\
Lateral shift / rim drop cap & 12 / 10\\
Release $(\Delta h,h_{\max})$ & $(30,180)$\\
Contact grid per axis & $Q_{20},Q_{50},Q_{80}$\\
\bottomrule
\end{tabular*}\par}
\end{minipage}\par\smallskip

After an empty grasp of a verified flat package, we recheck its identity only if the planner requests the same package again. If verification fails, control returns to the planner. Otherwise, we recompute the nominal waypoint and sample alternative contacts within the verified box. We form a quantile grid along the horizontal gripper axes using points at or above the median height. We snap each candidate to its nearest retained sample in the horizontal plane and remove duplicates. The nominal waypoint is replaced only if the minimum palm overlap strictly decreases. Among tied alternatives we prefer the sample closest to the coordinate-wise median of the retained points.

\head{What the controller knows}
We back-project the entire pre-inspection depth image, excluding points inside the initial palm. After verification, we score pre-descent, if present, and descent separately. Each swept volume is the convex hull of the palm mesh at both endpoints. A point may count twice. Scoring requires neither object labels nor simulator object poses.

\section{Paired interventions}

\subsection{Evaluation units}

For each backbone, the ablations reported here cover 1,140 episodes. We evaluate 12 policies, including Free-RUA, on 60 starts each and six depth perturbations on the same 60 starts. Three additional Object controls use 20 starts each. The Object subset of a 60-start run is counted only once. Each task uses initial states 0 and 1. Before the first decision, we check the simulator state, object and fixture poses, instruction, scene and wrist images and registered depth against the reference for that start.

We pair each alternative with Free-RUA from Table~\ref{tab:archive} by backbone, suite, task and initial state. In Table~S3, a win means only Free-RUA succeeds and a loss means only the alternative succeeds.

\par\smallskip\noindent\begin{minipage}{\columnwidth}
\capline{Table S3}{Free-RUA wins/losses against the alternatives in Tables~\ref{tab:geometry} and~\ref{tab:views}, over 60 matched starts per backbone.}
{\centering\footnotesize\setlength{\tabcolsep}{1pt}\renewcommand{\arraystretch}{1.10}
\begin{tabular*}{\columnwidth}{@{\extracolsep{\fill}}lrr@{}}
\toprule
Alternative & Qwen & InternVL\\
\midrule
Generic projection & 27/2 & 21/0\\
Local point cloud & 3/0 & 3/3\\
w/o Grasp offset & 11/0 & 7/1\\
w/o Rim compensation & 7/3 & 9/0\\
w/ Fixed release offset & 15/0 & 13/2\\
w/o Retry correction & 7/1 & 8/2\\
Box and depth & 10/2 & 14/1\\
Always refine & 23/0 & 18/3\\
Selective refinement & 2/2 & 7/1\\
No point refinement & 6/0 & 7/2\\
Unused point query & 0/1 & 3/0\\
\bottomrule
\end{tabular*}\par}
\end{minipage}\par

\head{Joint comparison}

Generic projection uses the box center for a verified region or a direct depth lookup, and the selected pixel otherwise. It uses local median depth and adds 50\,mm for placement. It bypasses the revised contact for an empty grasp. This intervention changes multiple rules, so its effect cannot be attributed to a single offset.

\subsection{Individual interventions}

\head{Grasp and transport}

The grasp intervention preserves the local median of measured points but sets the inward and downward grasp offsets to zero. The rim intervention keeps the rim grasp and removes only the stored horizontal compensation at placement. The local point-cloud alternative estimates solid, rim and basket targets from nearby 3D samples.

\head{Release and recovery}

The fixed release rule uses 50\,mm of base clearance without the container or compartment shift. Rim compensation and retry increments remain active. The recovery intervention keeps replanning but removes geometry-dependent adjustments following an unsuccessful attempt, including contact revision for a verified package.

\head{Observation policy}

The first three policies in Table~\ref{tab:views} omit wrist inspection. \emph{Box and depth} uses the box center whenever a point would be needed. \emph{Always refine} requests and uses a point for every localized crop. \emph{Selective refinement} asks for a point only when the box and depth are insufficient. Its Object subset is called \emph{No wrist inspection} in Table~\ref{tab:identity}. The remaining interventions retain wrist inspection. \emph{No point refinement} replaces a fine point with the box center. \emph{Unused point query} adds a query on the direct depth branch and discards its answer.

\head{Counting calls}
For each threshold in Fig.~\ref{fig:budget}, we count successful episodes with at most that many attempted VLM requests and divide by all 60 starts. The thresholds are applied retrospectively. During execution, only the episode deadline and decision cap limit the number of requests.

\section{Inspection and contact revision}
\subsection{Controls on the Object suite}
All policies in Table~\ref{tab:identity} share the planner, feasibility checks and motion controller. We reuse the 20 Object starts from \emph{Selective refinement} for \emph{No wrist inspection}. The other three controls each contribute 20 additional episodes per backbone.

\head{No wrist inspection}
Use the semantic box and crop path for flat packages. This bypasses label verification and the retry specific to a verified package. Ordinary geometric recovery remains available.

\head{No contact revision}
Keep wrist inspection and use the verified component to compute the nominal grasp. Disable only the search for a contact with lower palm overlap. This isolates contact revision from the broader retry intervention in Table~\ref{tab:geometry}.

\head{Static crops}
Use the same depth proposals and word test, but read an external crop without moving the wrist. Contact revision remains available. An unsuccessful scan may revisit the same image.

\head{No extra cues}
Remove supplemental product descriptions from the grounding prompt. The canonical phrases and the planner's category examples remain available.

\par\smallskip\noindent\begin{minipage}{\columnwidth}
\capline{Table S4}{Paired outcomes and mean episode time on the 20 Object starts in Table~\ref{tab:identity}. W/L counts Free-RUA wins/losses. Means include failures.}
{\centering\footnotesize\setlength{\tabcolsep}{1pt}\renewcommand{\arraystretch}{1.10}
\begin{tabular*}{\columnwidth}{@{\extracolsep{\fill}}lrrrr@{}}
\toprule
 & \multicolumn{2}{c}{Qwen} & \multicolumn{2}{c}{InternVL}\\
\cmidrule(lr){2-3}\cmidrule(l){4-5}
Policy & W/L & Time (s) & W/L & Time (s)\\
\midrule
Static crops & 5/0 & 79.85 & 6/0 & 42.83\\
No wrist inspection & 2/0 & 47.77 & 3/0 & 32.08\\
No contact revision & 2/0 & 53.51 & 4/0 & 41.60\\
No extra cues & 2/0 & 41.60 & 1/0 & 26.63\\
\textbf{Free-RUA} & -- & 33.84 & -- & 22.95\\
\bottomrule
\end{tabular*}\par}
\end{minipage}\par

\begin{table}[!htbp]
\par\smallskip\noindent\begin{minipage}{\columnwidth}
\capline{Table S5}{Object subset of the geometric interventions in Table~\ref{tab:geometry}. Each entry counts successes over 20 starts with the observation policy held fixed.}
{\centering\footnotesize\setlength{\tabcolsep}{1pt}\renewcommand{\arraystretch}{1.10}
\begin{tabular*}{\columnwidth}{@{\extracolsep{\fill}}lrr@{}}
\toprule
Policy & Qwen & InternVL\\
\midrule
w/o Grasp offset & 15 & 14\\
w/o Rim compensation & 20 & 16\\
w/ Fixed release offset & 13 & 11\\
w/o Retry correction & 18 & 16\\
\textbf{Free-RUA} & 20 & 19\\
\bottomrule
\end{tabular*}\par}
\end{minipage}\par
\end{table}

\subsection{Identity evidence and grasp recovery}

Table~S4 shows that Free-RUA retains every Object success of each control. With wrist inspection retained, contact revision recovers two starts on Qwen and four on InternVL. Table~S5 measures the broader effect of disabling retry corrections across object geometries. The two comparisons use different controls, so their gains cannot be added.

\subsection{A worked trajectory}
\begin{figure}[!htbp]
\noindent\includegraphics[width=\columnwidth]{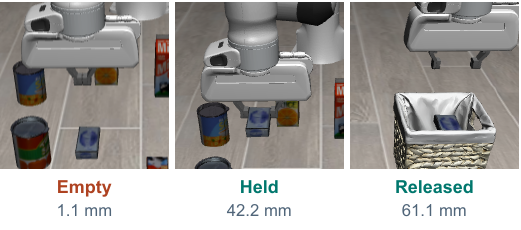}
\capline{Fig. S1}{A recorded sequence from Object task 1, start 1, illustrating the package in Fig.~\ref{fig:overview}.}
\end{figure}
In Fig.~S1, the planner emits \emph{cream cheese box} and the flat-solid class. The first visit reads butter. The second transcript contains both required words. The fingers close to 1.1\,mm. On the repeated request, the original and revised world contacts in millimeters are
\[
 (65.0,-104.5,14.3),\qquad(34.3,-118.2,20.0).
\]
The displacement is 34.08\,mm before rounding. The number of scene samples within the swept palm volume falls from 1,839 to 1,106. A close command followed by a width of 42.2\,mm permits placement. After release, 61.1\,mm is interpreted as open because the last command was open. The three steps use three, three and two calls. The successful basket placement uses no fine-point query.
The finger separation is a local signal. It cannot verify the identity of the object or the final spatial relation. The simulator checks both through the task predicate.

\section{Replaying the release from a held state}
\subsection{Holding the starting conditions fixed}
For each of five Object tasks, we replay four held states from starts 2--5 (Table~S6). These states are separate from starts 0 and 1 used for the full episodes. The simulator verifies that the requested object is held before the intervention. The replay restores the same physics checkpoint when replaying the prefix alone does not reproduce it. It checks state equality, the external RGB array and the calibrated camera matrix before each arm. The held-object check is used for experimental control only.

Write $B=(b_{xy},b_z)$ for the original target and $C=(c_{xy},c_z)$ for the geometry-based one. Recombine the logged values into $Z=(b_{xy},c_z)$ and $X=(c_{xy},b_z)$ without further model calls. The original and geometry-based targets need not share a pixel or depth estimate. The differences therefore include both a change of anchor and a change of offset.

\par\smallskip\noindent\begin{minipage}{\columnwidth}
\capline{Table S6}{Complete replay outcomes. Each row is an Object task/start pair. The displacement columns give $\|c_{xy}-b_{xy}\|_2$ and $c_z-b_z$ in millimeters. A one indicates native success.}
{\small\centering
\setlength{\tabcolsep}{5pt}
\begin{tabular}{@{}lrrrrrr@{}}
\toprule
ID & XY & Height & B & Z & X & C\\
\midrule
0/2 & 91.6 & 62.3 & 0 & 1 & 0 & 0\\
0/3 & 47.1 & 81.8 & 0 & 0 & 0 & 0\\
0/4 & 48.1 & 78.6 & 0 & 0 & 1 & 1\\
0/5 & 89.3 & 65.2 & 0 & 0 & 0 & 0\\
2/2 & 46.3 & 81.1 & 0 & 1 & 0 & 1\\
2/3 & 91.4 & 62.9 & 0 & 0 & 1 & 1\\
2/4 & 52.0 & 72.9 & 0 & 1 & 0 & 1\\
2/5 & 46.3 & 80.3 & 0 & 1 & 0 & 1\\
3/2 & 53.6 & 79.5 & 0 & 1 & 1 & 1\\
3/3 & 42.9 & 90.1 & 0 & 1 & 0 & 1\\
3/4 & 91.4 & 62.4 & 0 & 0 & 1 & 1\\
3/5 & 50.1 & 74.6 & 0 & 1 & 1 & 1\\
4/2 & 47.1 & 82.6 & 0 & 0 & 0 & 0\\
4/3 & 47.9 & 79.2 & 0 & 0 & 0 & 0\\
4/4 & 89.2 & 64.8 & 0 & 0 & 0 & 0\\
4/5 & 47.7 & 78.2 & 0 & 0 & 0 & 0\\
5/2 & 48.4 & 78.9 & 1 & 1 & 0 & 1\\
5/3 & 50.6 & 73.6 & 0 & 1 & 0 & 1\\
5/4 & 49.2 & 76.5 & 0 & 1 & 0 & 1\\
5/5 & 50.1 & 73.3 & 1 & 1 & 0 & 1\\
\midrule
Success &&&2&11&5&13\\
\bottomrule
\end{tabular}\par}
\end{minipage}\par
The median horizontal displacement is 49.6\,mm and the median height change is 77.4\,mm. Because the reference points can differ, the displacement from $B$ to $C$ need not equal the nominal offset in Table S2b.

\head{Reading the rows}
For task 5, starts 2 and 5 succeed with B and fail with X. These are the two horizontal regressions at the original height. Both succeed with C. Across all starts C retains both successes of B and gains eleven more. The verification script checks that every hybrid preserves exactly the logged coordinates of the designated parents.
\subsection{Why the two coordinates matter}
\begin{figure}[!htbp]
\noindent\includegraphics[width=\columnwidth]{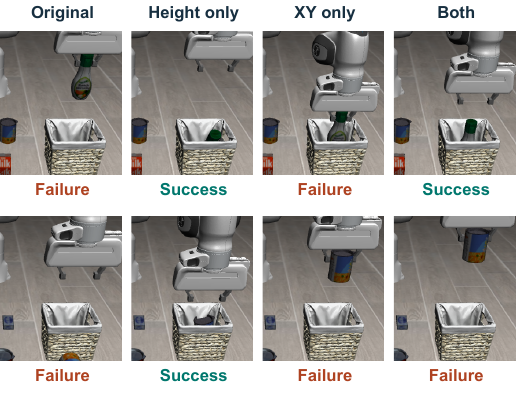}
\capline{Fig. S2}{Final observations for the four targets in Table~S6. The rows show salad dressing (task 2, start 2) and alphabet soup (task 0, start 2). The geometry target succeeds in the first case. In the second, only $Z$ succeeds.}
\end{figure}

\par\smallskip\noindent\begin{minipage}{\columnwidth}
\capline{Table S7}{Controller events out of 20 per arm. Contact includes ordinary touches during descent. A release command need not result in task success.}
{\small\centering
\begin{tabular}{@{}lrrrr@{}}
\toprule
Event & B & Z & X & C\\
\midrule
Stalled descent &11&0&0&0\\
Basket contact on descent &15&5&0&0\\
Release command issued &4&15&5&13\\
Successful placement &2&11&5&13\\
\bottomrule
\end{tabular}\par}
\end{minipage}\par
\head{Vertical substitution}
Figure~S2 illustrates two replays. Table~S7 distinguishes descent contacts, release commands and task success. At the original horizontal position, changing the height gains nine successes and loses none. At the revised horizontal position, it gains eight and loses none.

\head{Horizontal substitution}
At the original height, the horizontal change converts five failures but loses two successes. At the revised height, it gains three and loses one. The horizontal change prevents observed descent contacts in both comparisons, yet only five commands reach release at the original height.

\head{Persistent failures}
For ketchup (task 4), none of the four starts succeeds under any combination. For BBQ sauce and tomato sauce, C succeeds on every start. The 13/20 aggregate therefore hides substantial object dependence. These runs do not identify a cause for each missed release. They also cannot estimate how often the controller will acquire these held states during an entire episode.

\section{Baseline adaptation and evaluation protocols}
\subsection{Evaluation protocol}
Table~\ref{tab:archive} uses Spatial, Object and Long, with starts 0 and 1 for each of ten tasks per suite. We evaluate the eight shared-controller baselines and Free-RUA separately with Qwen3.8-27B and InternVL3.5-14B. Each post-trained agent uses its own checkpoint or service and contributes one set of 60 trials.

\head{Reset and timing}
The paired Free-RUA runs allow 20 decisions and 300\,s after reset and state verification, including planning, inference and motion. LIBERO checks the task predicate. We apply the same time threshold retrospectively to the three SoM variants, MOKA and 30 PIVOT trials per backbone. For some archived trials, only the start index and initial images are available to check alignment. Means include failures. We cap time at 300\,s and retain all logged steps. For archived runs, steps cover the full recorded trajectory. For Free-RUA we count the control monitor's steps. Both statistics include early terminations. A short episode can therefore reflect failure before the first action.

\head{Environment}
The paired runs use LIBERO 0.1.0, MuJoCo 3.2.3, robosuite 1.4.0 and vLLM 0.21.0 on 80\,GB A100 GPUs. Server load and allocation can vary.

\head{Success by deadline}
For Fig.~\ref{fig:time}, we count trials that reach the goal by each deadline. All 60 trials remain in the denominator, including early failures. PEAR records no successes at any deadline.

\subsection{LIBERO-PRO Object protocol}
For Table~\ref{tab:pro} we use the benchmark's four Object perturbations. \emph{Position swap} changes object locations. \emph{Rephrased instruction} changes the wording of the same goal. \emph{Changed target} requests a different object. \emph{Modified objects} changes object size or appearance.

For each condition we load initial states 0 and 1 for each of ten tasks from the corresponding benchmark assets. This gives 20 trials per condition and 80 per backbone. For each task, condition and start, we verify that the simulator state, instruction, scene and wrist images and registered depth match across backbones. Each episode allows up to 20 decisions and 300\,s. A trial counts as successful if the simulator reports the goal before timeout.

\subsection{Post-trained agents}
\head{Fast-RUA}
We run Fast-RUA-27B-SFT locally with its LIBERO execution environment. Generated programs use SAM3 for segmentation and access scene depth through the agent's tools. We restore the benchmark object and fixture poses before execution.

\head{PEAR}
We load the LIBERO-only reinforcement learning checkpoint. The model receives external and wrist images and returns a structured arm and gripper command. PEAR's controller converts it to LIBERO actions and returns updated observations for the next decision.

\head{PyRUA-Coder 1.0}
The authors' hosted service generates Python code for the Coder environment. Its perception and control tools operate on the simulated Panda. The service receives the results of tool execution before the next program is generated. Timing includes network requests. We count the first goal event, giving 25 successes. Two Long episodes lose the goal state before termination, leaving 23 under a terminal-only criterion.

\subsection{Shared-controller baselines}
Each policy in Table~S8 supplies an action and target to the same Panda controller for approach, descent, gripper actuation and retreat. Inputs, available actions and feedback differ across policies.

\par\smallskip\noindent\begin{minipage}{\columnwidth}
\capline{Table S8}{Inputs and target selection for the eight Table~\ref{tab:archive} baselines that share the Free-RUA motion controller.}
{\centering\footnotesize\setlength{\tabcolsep}{1pt}\renewcommand{\arraystretch}{1.13}
\begin{tabular*}{\columnwidth}{@{\extracolsep{\fill}}lll@{}}
\toprule
Policy & Input to the decision & Target selection\\
\midrule
SoM, single view & Marked scene & Region ID\\
SoM, dual view & Scene and wrist & Region ID\\
SoM + graph & Views, crops, relations & Region ID\\
MOKA & Keypoints and grid & Mark and height\\
PIVOT & Sampled image points & Final pixel\\
ZoomClick & Scene and subregions & Mapped pixel\\
ReKep & Numbered keypoints & Optimized 3D point\\
CaP & Object query API & Program arguments\\
\bottomrule
\end{tabular*}\par}
\end{minipage}\par

\head{SoM variants}
We number detections in the external view. Each mark stores a 3D point obtained by back-projecting the box center with the median depth of its central 30\% in each dimension. The controller resolves the selected ID against the current view before applying the predicted offset. Single view selects a mark from the annotated scene. Dual view adds a simultaneous wrist image while keeping the same external IDs. SoM + graph also supplies candidate crops and spatial relations computed from RGB-D observations.

\head{MOKA}
We overlay object keypoints from segmentation and a grid on the table plane. The model selects a marked contact for a pick or a destination and height for a placement. We back-project object keypoints using local depth and read grid coordinates from the table plane. The selected height tier sets the placement clearance.

\head{PIVOT}
We sample candidate pixels in the projected workspace. Over three rounds, the model ranks marked candidates and we resample around its choices. We back-project the final pixel with local median depth. For a placement, the model can request an additional 8\,cm of clearance.

\head{ZoomClick}
We use the released search routine with a manipulation prompt. The model searches the scene and its quadrants, then localizes in a crop. For $448\times448$ images we set the minimum crop side to 224 pixels. We map the pixel back to the original image and use median depth in a $7\times7$ neighborhood.

\head{ReKep}
We back-project marked keypoints and optimize one 3D target per decision under the model's spatial constraints. The shared controller plans the motion path.

\head{CaP}
Python programs query simulator object names, poses and boxes, bypassing visual localization. We map tabletop coordinates to gripper targets for the shared pick and place primitives, accounting for the tool offset and pick bias. Figure~\ref{fig:trajectories} shows replays.

\head{AI assistance}
OpenAI Codex assisted with writing Appendices A--H, preparing figures and computing summaries from experiment records.
\section{Inference Cost and Depth Robustness}

\subsection{Accounting for model requests}

We count each attempted request, including those interrupted by the deadline. The four stage columns below count saved records. A request in flight when the deadline expires can therefore contribute to the total without a stage record.

\par\smallskip\noindent\begin{minipage}{\columnwidth}
\capline{Table S9a}{VLM requests over 60 starts per policy. The stage counts for generic projection and Free-RUA underlie Fig.~\ref{fig:stages}. Read denotes wrist transcription.}
{\centering\footnotesize\setlength{\tabcolsep}{1pt}\renewcommand{\arraystretch}{1.10}
\begin{tabular*}{\columnwidth}{@{\extracolsep{\fill}}lrrrrr@{}}
\toprule
Policy & Plan & Box & Point & Read & Total\\
\midrule
\multicolumn{6}{l}{\emph{Qwen3.8-27B}}\\
Generic projection & 1005 & 891 & 247 & 385 & 2529\\
Always refine & 896 & 896 & 882 & 0 & 2674\\
Unused point query & 513 & 462 & 462 & 220 & 1658\\
Free-RUA & 510 & 446 & 146 & 246 & 1350\\
\multicolumn{6}{l}{\emph{InternVL3.5-14B}}\\
Generic projection & 1048 & 957 & 269 & 185 & 2459\\
Always refine & 945 & 944 & 923 & 0 & 2812\\
Unused point query & 707 & 673 & 673 & 32 & 2085\\
Free-RUA & 684 & 652 & 236 & 32 & 1604\\
\bottomrule
\end{tabular*}\par}
\end{minipage}\par

Relative to Free-RUA, generic projection (Table~S9a) records 495 more planning requests and 445 more box queries with Qwen. The corresponding differences with InternVL are 364 and 305. Both policies use the same observation rules. A change in the waypoint affects what the robot sees next and whether it needs to plan again.

The unused query never changes the current target directly. It consumes inference time and subsequent model outputs may differ. Its cost is an episode-level difference between policies, not a latency measurement for an isolated request.

\subsection{Sensitivity to corrupted depth}

We perturb valid depth samples greater than 50\,mm before localization. Gaussian noise is independent and zero mean. In a separate test, we set individual samples to zero with probability $p$. Each condition uses a random stream seeded by suite, task and initial state. The simulator, calibration, motion controller and goal predicate are unchanged.

\par\smallskip\noindent\begin{minipage}{\columnwidth}
\capline{Table S9b}{Success counts by suite for Fig.~\ref{fig:depth}. Each condition covers 20 starts in each of Spatial, Object and Long.}
{\centering\footnotesize\setlength{\tabcolsep}{1pt}\renewcommand{\arraystretch}{1.10}
\begin{tabular*}{\columnwidth}{@{\extracolsep{\fill}}lrrrrrrrr@{}}
\toprule
 & \multicolumn{4}{c}{Qwen} & \multicolumn{4}{c}{InternVL}\\
\cmidrule(lr){2-5}\cmidrule(l){6-9}
Policy & S & O & L & All & S & O & L & All\\
\midrule
Clean & 13 & 20 & 9 & 42 & 11 & 19 & 4 & 34\\
Noise 2 mm & 12 & 20 & 10 & 42 & 9 & 18 & 4 & 31\\
Noise 5 mm & 12 & 20 & 10 & 42 & 10 & 18 & 6 & 34\\
Noise 10 mm & 12 & 20 & 9 & 41 & 10 & 18 & 4 & 32\\
Drop 5\% & 13 & 20 & 9 & 42 & 10 & 16 & 5 & 31\\
Drop 10\% & 13 & 20 & 9 & 42 & 11 & 18 & 4 & 33\\
Drop 20\% & 13 & 20 & 9 & 42 & 11 & 18 & 6 & 35\\
\bottomrule
\end{tabular*}\par}
\end{minipage}\par

At the largest noise level (Table~S9b), Free-RUA solves 41 trials on Qwen and 32 on InternVL. With 20\% dropout, the counts are 42 and 35. The direction of the change is inconsistent across settings. These observations give no evidence that adding noise improves the method.

The perturbations leave many neighboring samples intact. A local depth median can still use those measurements. Errors covering a whole object boundary or a systematic camera misalignment could have a different effect.

\section{Robot-use agents in Figure~\ref{fig:systems}}
\subsection{Deployment on the simulated Panda}
Figure~\ref{fig:systems} compares VIA, OpenRUA, Robo-Harness K1 and Show-Harness-ZS with Free-RUA. We run each of the four agents with each frozen backbone on the same 60 LIBERO task and start indices as Table~\ref{tab:archive}. The Free-RUA bars reuse the Table~\ref{tab:archive} runs. Each combination covers 20 starts from each of the three suites. We exclude the Free-RUA reference bars from the failure analysis in Table~S10.

\head{Model and robot interfaces}
We route each agent's model requests to Qwen3.8-27B or InternVL3.5-14B, preserving the agent's observation sequence, action vocabulary and execution loop. The adapters translate model messages and connect the agent's commands to the simulated Panda. Each agent retains its own motion interface. We restore the designated start before execution. Agents read the task through their own interfaces, so the wording can differ for the same task index.

\head{VIA}
We retain VIA's camera views, virtual gripper, tool calls and waypoint controller. The adapter reads the workspace height from the current arena and shifts the point-cloud height filters and projection origin together. This keeps the displayed scene and the commanded waypoints in the same frame across floor and tabletop tasks. The model receives tool responses in its history and can inspect the scene before submitting a waypoint. The adapter translates function names and arguments between the tool protocol and the local model interface. Timing starts at agent launch.

\head{OpenRUA}
We translate the agent's model requests and tool responses while retaining its program execution environment. Generated programs interact with the Panda through ROS~2 and MoveIt. A bridge connects this control stack to the LIBERO scene. A program can inspect the environment and call planning tools before sending a trajectory to the bridge. We count control steps at the simulator, so a program launch or a tool invocation alone does not increment this count.

\head{Robo-Harness K1}
We retain the v1.1 tool definitions, history, image tracking and default geometric grasp candidates. K1 reads the instruction from the environment's BDDL task file and receives 384-pixel images. Qwen uses its native tool template. The InternVL template serializes the same tools and history. K1 processes the first proposed call and validates its arguments before execution. The limits are 2,400 control steps, 400 model calls and 300\,s from loop entry.

\head{Show-Harness-ZS}
We use the zero-shot LIBERO policy with external and wrist views. After restoring the specified simulator state, we refresh the robot controller and observations and reset the tool orientation reference. For floor scenes we use the simulator's support plane as the height reference. The policy chooses successive movements and uses its observation history for recovery. The backend supplies a new pair of camera frames when the agent requests an observation.

\subsection{Execution outcomes}
We evaluate task completion with the LIBERO goal predicate. Each agent has an online 300\,s deadline. A timeout and a termination before the deadline without success are separate outcomes in Fig.~\ref{fig:systems}. We retain both in the denominator, including episodes with no logged motion.

\head{Deadline versus early termination}
Across the four agents and two backbones, none of the 480 trials reaches the goal. Of 240 trials per backbone, 234 reach the deadline with Qwen and 79 with InternVL. The remaining 167 trials end before the deadline. Table~S10 separates these failures by whether the simulator recorded a control step.

\par\smallskip\noindent\begin{minipage}{\columnwidth}
\capline{Table S10}{Failures before 300\,s for the four comparison agents in Fig.~\ref{fig:systems}. Columns count episodes with zero or at least one logged control step. Timeouts are excluded.}
{\centering\footnotesize\setlength{\tabcolsep}{2pt}\renewcommand{\arraystretch}{1.16}
\begin{tabular*}{\columnwidth}{@{\extracolsep{\fill}}lrrrr@{}}
\toprule
& \multicolumn{2}{c}{Qwen} & \multicolumn{2}{c}{InternVL}\\
\cmidrule(lr){2-3}\cmidrule(l){4-5}
Agent & Zero & $\geq 1$ & Zero & $\geq 1$\\
\midrule
VIA & 2 & 0 & 23 & 34\\
OpenRUA & 3 & 0 & 59 & 0\\
Robo-Harness K1 & 0 & 0 & 0 & 0\\
Show-Harness-ZS & 0 & 1 & 0 & 45\\
\midrule
Total & 5 & 1 & 82 & 79\\
\bottomrule
\end{tabular*}\par}
\end{minipage}\par

\head{What the control logs establish}
Of the 167 early failures, 87 have no control step and 80 have at least one. A logged step establishes that execution reached the simulator. It does not establish object contact, a stable grasp or a successful placement.

\head{Differences across agents}
All 62 early OpenRUA failures occur before a control step. Its other 58 trials time out, also without a logged step. In contrast, every early Show-Harness-ZS failure includes a control step. VIA exhibits both patterns on InternVL, with 23 early failures before a step and 34 after at least one step.

All 120 K1 episodes time out, which explains its zero counts in Table~S10. Among these timeouts, 11 InternVL episodes and no Qwen episodes record a control step. Thus a timeout alone does not tell us whether motion began.

\head{Checking the model interface}
For K1, we reconstructed the model inputs from 944 recorded requests. We checked the tool definitions, task and preceding tool results against the inputs to the serving templates. The tool definitions matched for all 944 requests. This check establishes which tools were presented to the model, but does not establish that the model used them correctly.

\head{Interpretation}
These outcomes characterize the four Panda deployments under the specified models and deadline. Differences in camera access, tools, controller interfaces and timer start points remain part of the comparison. The logs distinguish when execution ended but cannot identify a single cause for every failure.

\begin{thebibliography}{10}
\providecommand{\url}[1]{#1}
\csname url@samestyle\endcsname
\providecommand{\newblock}{\relax}
\providecommand{\bibinfo}[2]{#2}
\providecommand{\BIBentrySTDinterwordspacing}{\spaceskip=0pt\relax}
\providecommand{\BIBentryALTinterwordstretchfactor}{4}
\providecommand{\BIBentryALTinterwordspacing}{\spaceskip=\fontdimen2\font plus
\BIBentryALTinterwordstretchfactor\fontdimen3\font minus
  \fontdimen4\font\relax}
\providecommand{\BIBforeignlanguage}[2]{{%
\expandafter\ifx\csname l@#1\endcsname\relax
\typeout{** WARNING: IEEEtran.bst: No hyphenation pattern has been}%
\typeout{** loaded for the language `#1'. Using the pattern for}%
\typeout{** the default language instead.}%
\else
\language=\csname l@#1\endcsname
\fi
#2}}
\providecommand{\BIBdecl}{\relax}
\BIBdecl

\bibitem{yang2023som}
J.~Yang, H.~Zhang, F.~Li, X.~Zou, C.~Li, and J.~Gao, ``Set-of-mark prompting
  unleashes extraordinary visual grounding in {GPT-4V},'' \emph{arXiv preprint
  arXiv:2310.11441}, 2023.

\bibitem{fang2024moka}
K.~Fang, F.~Liu, P.~Abbeel, and S.~Levine, ``{MOKA}: Open-world robotic
  manipulation through mark-based visual prompting,'' in \emph{Proc. RSS},
  2024.

\bibitem{nasiriany2024pivot}
S.~Nasiriany, F.~Xia, W.~Yu \emph{et~al.}, ``{PIVOT}: Iterative visual
  prompting elicits actionable knowledge for {VLMs},'' in \emph{Proc. ICML},
  2024.

\bibitem{kim2024openvla}
M.~J. Kim, K.~Pertsch, S.~Karamcheti \emph{et~al.}, ``{OpenVLA}: An open-source
  vision-language-action model,'' in \emph{Proc. CoRL}, 2024.

\bibitem{guo2026fastrua}
Y.~Guo, H.~Yan, Z.~Zhong \emph{et~al.}, ``{Fast-RUA}: Post-training a real-time
  robot-use agent,'' \emph{arXiv preprint arXiv:2612.06021}, 2026.

\bibitem{liang2023cap}
J.~Liang, W.~Huang, F.~Xia \emph{et~al.}, ``Code as policies: Language model
  programs for embodied control,'' in \emph{Proc. ICRA}, 2023.

\bibitem{chu2026openrua}
Z.~Chu, E.~T. Barr, C.~Le~Goues \emph{et~al.}, ``{OpenRUA}: Robot-use agents
  are zero-shot visuomotor policies,'' \emph{arXiv preprint arXiv:2610.02459},
  2026.

\bibitem{huang2024rekep}
W.~Huang, C.~Wang, Y.~Li, R.~Zhang, and L.~Fei-Fei, ``{ReKep}: Spatio-temporal
  reasoning of relational keypoint constraints for robotic manipulation,'' in
  \emph{Proc. CoRL}, 2024.

\bibitem{apvlm}
V.~Sripada, S.~Carter, F.~Guerin, and A.~Ghalamzan, ``{AP-VLM}: Active
  perception enabled by vision-language models,'' \emph{arXiv preprint
  arXiv:2409.17641}, 2024.

\bibitem{passive}
S.~Lee, S.~Mo, and W.-S. Han, ``Rethinking active perception with passive
  {VLMs},'' \emph{arXiv preprint arXiv:2612.03306}, 2026.

\bibitem{liu2026activevla}
Z.~Liu, Y.~Gu, Y.~Wang, X.~Xue, and Y.~Fu, ``{ActiveVLA}: Injecting active
  perception into vision-language-action models for precise {3D} robotic
  manipulation,'' \emph{arXiv preprint arXiv:2601.08325}, 2026.

\bibitem{lookact}
J.~Geng, Z.~Liu, Y.~Wu, Y.~Gu, and Y.~Fu, ``Look before you act: Bridging
  active perception and vision-language-action models via observation-aligned
  data adaptation,'' \emph{arXiv preprint arXiv:2610.23378}, 2026.

\bibitem{liu2023libero}
B.~Liu, Y.~Zhu, C.~Gao \emph{et~al.}, ``{LIBERO}: Benchmarking knowledge
  transfer for lifelong robot learning,'' in \emph{Proc. NeurIPS}, 2023.

\bibitem{qwen}
{Qwen Team}, ``{Qwen3.8-27B} model card,'' Hugging Face, Qwen/Qwen3.8-27B,
  2026.

\bibitem{intern}
W.~Wang, Z.~Gao, L.~Gu \emph{et~al.}, ``{InternVL3.5}: Advancing open-source
  multimodal models in versatility, reasoning, and efficiency,'' \emph{arXiv
  preprint arXiv:2508.18265}, 2025.

\bibitem{via}
H.~Hu, J.~Gao, P.~Sundaresan, S.~Sharma, J.~Bohg, and D.~Sadigh, ``{VIA}:
  Visual interface agent for robot control,'' \emph{arXiv preprint
  arXiv:2607.11119}, 2026.

\bibitem{k1}
Z.~Li, Y.~Zhang, W.~Li \emph{et~al.}, ``{Robo-Harness K1}: Harnessing robot-use
  agents via perception augmentation,'' \emph{arXiv preprint arXiv:2609.29389},
  2026.

\bibitem{chen2026showharness}
Y.~Chen, Z.~Bai, Z.~Cao \emph{et~al.}, ``{Show-Harness}: Just a {VLM} agent can
  play robots,'' \emph{arXiv preprint arXiv:2609.10522}, 2026.

\bibitem{pear}
J.~Tang, Z.~Zhang, J.~Guo \emph{et~al.}, ``Training reasoning models in
  simulation to natively use real robots,'' \emph{arXiv preprint
  arXiv:2611.18562}, 2026.

\bibitem{jiang2025zoomclick}
Z.~Jiang, S.~Xie, W.~Li, W.~Zu, P.~Li \emph{et~al.}, ``Zoom in, click out:
  Unlocking and evaluating the potential of zooming for {GUI} grounding,''
  \emph{arXiv preprint arXiv:2512.05941}, 2025.

\bibitem{si2026pyrua}
R.~Si, G.~Lv, J.~Huang, H.~Wang, X.~Zhang \emph{et~al.}, ``{PyRUA-Coder 1.0}:
  Towards a real-time open-world robot-use agent,'' \emph{arXiv preprint
  arXiv:2612.17172}, 2026.

\bibitem{zhou2025liberopro}
X.~Zhou, Y.~Xu, G.~Tie \emph{et~al.}, ``{LIBERO-PRO}: Towards robust and fair
  evaluation of vision-language-action models beyond memorization,''
  \emph{arXiv preprint arXiv:2510.03827}, 2025.

\end{thebibliography}
\end{document}